%% file: main.tex
\documentclass[10pt,twocolumn,letterpaper]{article}

 \usepackage{wacv}                       

\input{preamble}

\definecolor{wacvblue}{rgb}{0.21,0.49,0.74}
\usepackage[pagebackref,breaklinks,colorlinks,allcolors=wacvblue]{hyperref}

\def\wacvPaperID{18} 
\def\confName{WACV}
\def\confYear{2027}

\title{A Vision for Hierarchical World Models for City-Scale Intelligence}

\author{
    Muhammad Shahbaz, Fazle Rahat, Saumya Gupta, Shaurya Agarwal  \\
    University of Central Florida  \\
    {\tt\small \{muhammad.shahbaz, fazle.rahat, saumya.gupta, shaurya.agarwal\}@ucf.edu}
}

\begin{document}
\maketitle

\input{sec/0_abstract}

\input{sec/1_intro}

\input{sec/2_background}
\input{sec/3_why_a_city_not_one_wm}

\input{sec/4_HWM_for_a_city}
\input{sec/5_formal_account}
\input{sec/6_worked_examplee}
\input{sec/7_Open_problems}
\input{sec/8_conclusion}

{
    \small

\input{main.bbl}
}

\end{document}

%% file: preamble.tex
\usepackage{amsmath,amssymb}
\usepackage{graphicx}
\usepackage{booktabs}
\usepackage{multirow}
\usepackage{array}
\usepackage{tabularx}
\usepackage{makecell}
\usepackage{xcolor}
\usepackage{colortbl}
\usepackage{wasysym}          
\usepackage{enumitem}
\usepackage{caption}
\usepackage{microtype}
\usepackage{tikz}
\usetikzlibrary{arrows.meta,positioning,calc,fit,shapes.misc,backgrounds}
\usepackage{soul} 
\usepackage{tcolorbox}
\usepackage{array}
\usepackage{algorithm}
\usepackage[noend]{algpseudocode}
\usepackage[normalem]{ulem} 
\usepackage{float}
\usepackage{balance}

\renewcommand{\arraystretch}{1.08}
\newcolumntype{L}[1]{>{\raggedright\arraybackslash}p{#1}}
\newcolumntype{L}[1]{>{\raggedright\arraybackslash}p{#1}}
\newcolumntype{C}[1]{>{\centering\arraybackslash}p{#1}}
\usepackage{pifont}
\newcommand{\yes}{\ding{51}}
\newcommand{\no}{\ding{55}}
\newcommand{\partialmark}{$\circ$}

\newcommand{\up}{^{\uparrow}}
\newcommand{\dn}{^{\downarrow}}
\newcommand{\Ch}{\mathcal{C}}
\newcommand{\argmin}{\operatorname*{arg\,min}}

\definecolor{cA}{RGB}{247,196,130}
\definecolor{cB}{RGB}{176,222,182}
\definecolor{cC}{RGB}{199,186,232}
\definecolor{cObs}{RGB}{225,225,225}
\definecolor{cAct}{RGB}{248,190,190}
\definecolor{cEst}{RGB}{190,230,190}
\definecolor{cEmg}{RGB}{252,232,170}
\definecolor{cVis}{RGB}{230,230,230}

\definecolor{sgink}{RGB}{176,0,120}


%% file: sec/0_abstract.tex
\begin{abstract}

Cities are observed through vehicle cameras, roadside sensors, aerial platforms, and mobility records, yet these diverse sources rarely provide a unified view of how local events influence the wider urban system. World models offer a promising approach by learning predictive representations of an environment to support future decisions. However, extending them from individual vehicles or scenes to an entire city requires more than increasing model size: observations, interactions, and decisions must be coordinated across different spatial and temporal scales. We propose a vision of hierarchical world models (HWMs), a framework that organizes specialized world models across local sites, districts, and city-wide systems. Each model in the hierarchy follows an encode-predict-utilize process at its own temporal scale, sharing compact predictive representations with higher levels while receiving broader context and decision objectives from above. The framework addresses latent alignment, temporal coordination, and the feasibility of higher-level decisions through predictive rollouts. Using an illustrative example of two intersections, we argue why accurate local predictions alone may be insufficient for coordinated decisions across the urban network. 
We further discuss some open problems in the realization of hierarchical world models. This is a vision paper that establishes a structured foundation for multimodal urban state representation and hierarchical decision-making, providing a concrete research scope toward city-scale intelligence.
\end{abstract}

%% file: sec/1_intro.tex
\vspace{-15pt}
\section{Introduction}
\label{sec:intro}


Cities are big and their mobility systems are instrumented with diverse sensing technologies~\cite{guerrero2018sensors}. Vehicles use cameras, lidar, and radar~\cite{caesar2020nuscenes}; intersections rely on loop detectors and roadside cameras~\cite{yu2022dairv2x}; between intersections, road stretches are measured via cameras and road side units (RSUs); transit systems generate fare records~\cite{pelletier2011smartcard}; and low-altitude airspace can be monitored through drone trajectories~\cite{barmpounakis2020pneuma}. The decisions informed by these observations span diverse timescales: emergency braking operates at subsecond, signal control at the scale of seconds, curbs, transit stops metering over minutes, perimeter control over tens of minutes, and timetable planning or congestion pricing over much longer horizons. A city, therefore, is not a single large scene but a collection of interacting systems, each with its own sensors, action space, decision horizon, and governing authority.


World models (WMs) have emerged as a promising representation for mobility decision-making. A WM is a learned predictive model of how an environment evolves under actions or interventions~\cite{ha2018world,hafner2020dreamer}. It encodes observations into a latent state, predicts how that state evolves under candidate actions, and utilizes these predictions to support planning, control, learning, or simulation. This action-conditioned view is particularly relevant to transportation, where decisions do not merely anticipate future conditions but actively shape them. For example, a WM can predict how traffic might evolve if a signal phase were extended, a highway ramp metered, or a congestion toll changed. Research on mobility WMs has advanced most substantially at the ego-vehicle level, with generative driving models~\cite{hu2023gaia1,gao2024vista} and latent-space planners~\cite{hu2022mile,zhou2024dinowm}. Related efforts are beginning to extend this paradigm to other scales and settings, including intersections~\cite{dai2022tscworld}, connected vehicles~\cite{wang2025egocentric,liu2026physics}, roadside infrastructure~\cite{meng2026infrastructure}, and drones~\cite{zheng2026worldfly}.

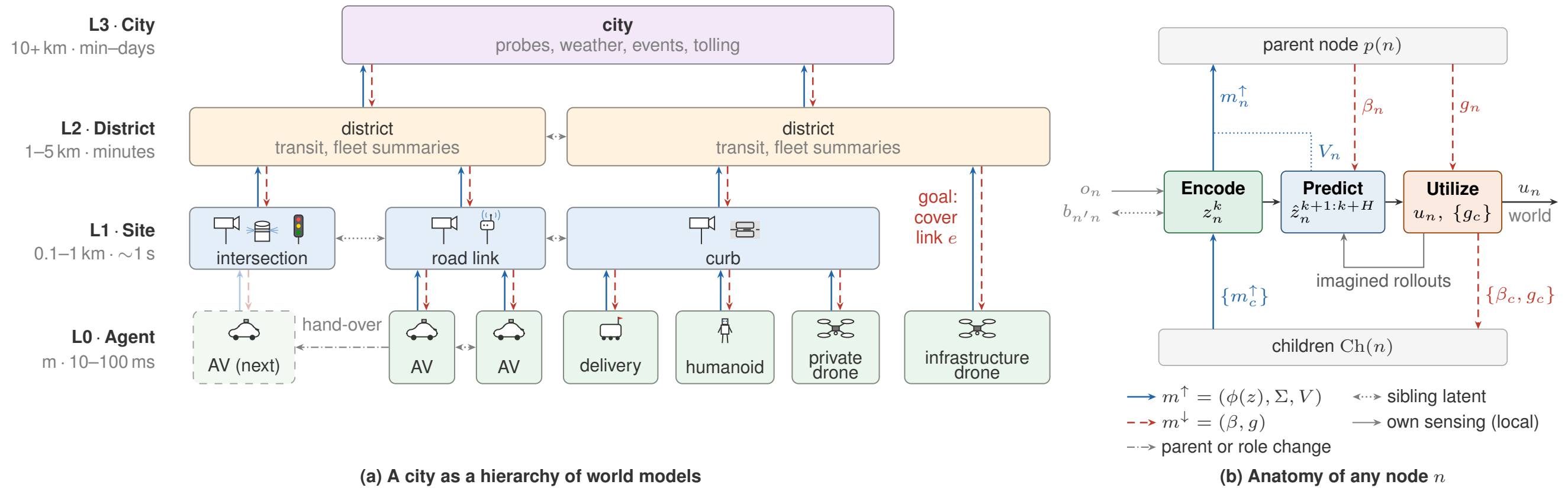
\begin{figure*}[t]
\centering
\resizebox{\textwidth}{!}{\input{fig/fig_hierarchyy}}
\vspace{-15 pt}
\caption{\textbf{Hierarchical world models for city-scale intelligence.} (a) Every box is a world model with its own sensors: mobile agents (L0), fixed-sensor sites (L1), districts (L2), and the city (L3), each at a coarser scope and slower clock. Raw streams stay local; nodes exchange compact messages, and siblings share boundary latents as direct inputs. Membership is dynamic: an AV can talk to different sites as it is moving, similar is the case of a private drone pursuing its own task (e.g., delivery drone) or a infrastructure drone being tasked by district to focus different locations (e.g.,``cover link $e$''). (b) Each node encodes its observations, sibling latents and children's messages; receives $m^{\downarrow}_n=(\beta_n,g_n)$ from parent; predicts rollouts using $\beta_n$; and incorporates goal from parent $g_n$ to choose direct actions $u_n$ and child goals $\{g_c\}$. It reports back to parent $m^{\uparrow}_n=(\phi_n(z_n),\Sigma_n,V_n)$ containing a summary, its uncertainty, and its feasibility.}
\vspace{-15pt}
\label{fig:hierarchy}
\end{figure*}




Despite this progress, existing mobility WMs remain centered on individual agents or bounded scenes. Even recent efforts toward ``city-scale'' WM, such as SceneDiffuser++~\cite{tan2025scenediffuser}, remain centered on the scene around a single autonomous vehicle, covering a trip of approximately one kilometre, with at most 128 other agents and a one-minute horizon, while realism degrades over time. Extending such models to an entire city encounters several compounding challenges (\cref{sec:why}). In this paper, we argue that city-scale intelligence will not come from one larger world model but from an organization of world models (\cref{fig:hierarchy}). As in a human organization, a line worker, a regional manager, and an executive maintain models at different levels of abstraction: summaries flow upward, goals flow downward, and feedback flows upward when a goal proves infeasible. This hierarchical principle echoes Simon’s theory of nearly decomposable systems~\cite{simon1962architecture} and hierarchical reinforcement learning~\cite{dayan1993feudal,vezhnevets2017feudal}. What is new in our setting is that world models can communicate in learned latents that carry explicit uncertainty and feasibility, enabling information and constraints to flow across levels of the hierarchy. Our contributions are as follows:
\begin{itemize}\setlength{\itemsep}{1pt} 
\item We characterize the limitations of monolithic city-scale world models, identifying the sensing requirements and five compounding challenges they face (\cref{sec:why}). 
\item We propose a vision of hierarchical world models (HWMs): a multi-level organization of specialized world models, with dynamic membership and aerial nodes, that coordinate through a small set of upward and downward messages (\cref{sec:hwm}).
\item We formalize the generic node, define both upstream and downstream, messaging between world models, feasibility estimates derived from imagined rollouts, cross-level clock coupling, and a single-window coordination procedure, treating iterative negotiation as an open extension (\cref{sec:math}). 
\item We illustrate the framework using a scaled-down two-intersection scenario, and specify a minimal proof-of-concept experiment with conditions, scenarios, and metrics designed to test the central hypothesis (\cref{sec:example}). 
\end{itemize}
This is a vision paper, not an empirical evaluation. The proposed hierarchy's advantage over independent local models remains a hypothesis, and we identify an experiment that could support or refute it.

%% file: fig/fig_hierarchyy.tex
\definecolor{hUp}{HTML}{2166AC}
\definecolor{hDn}{HTML}{C0392B}
\definecolor{hLat}{HTML}{7F7F7F}
\definecolor{hL0}{HTML}{EAF5EC}%
\definecolor{hL1}{HTML}{E4EEF8}%
\definecolor{hL2}{HTML}{FFF2DE}%
\definecolor{hL3}{HTML}{F3E8F7}%
\definecolor{hE}{HTML}{3A9D5D}
\definecolor{hP}{HTML}{2F6FB3}
\definecolor{hU}{HTML}{D35400}
\definecolor{hInk}{HTML}{333333}%
\begin{tikzpicture}[
  font=\sffamily\scriptsize, >={Stealth[length=3.2pt,width=2.6pt]},
  wm/.style={draw=#1!55!black, fill=#1, rounded corners=2.5pt, line width=0.45pt},
  up/.style={->, hUp, line width=0.6pt},
  dn/.style={->, hDn, line width=0.6pt, densely dashed},
  raw/.style={hLat, line width=0.45pt},
  lat/.style={<->, hLat, densely dotted, line width=0.6pt},
  hand/.style={->, hLat, line width=0.5pt, densely dashdotted},
  icon/.style={hInk, line width=0.45pt},
  nm/.style={font=\sffamily\scriptsize, text=hInk},
  sub/.style={font=\sffamily\scriptsize, text=hLat},
  lvl/.style={font=\sffamily\scriptsize\bfseries, text=hInk, anchor=east},
  clk/.style={font=\sffamily\scriptsize, text=hLat, anchor=east},
  lab/.style={font=\sffamily\scriptsize, inner sep=1pt},
]
\tikzset{
 camera/.pic={\draw[icon] (0,-0.2)--(0,0.02); \draw[icon,fill=white] (-0.16,0.02) rectangle (0.1,0.16);
   \draw[icon,fill=white] (0.1,0.05)--(0.18,0.0)--(0.18,0.18)--(0.1,0.13)--cycle;},
 lidar/.pic={\draw[icon,fill=white] (-0.1,-0.16) rectangle (0.1,0.08);
   \draw[icon,fill=white] (0,0.08) ellipse (0.1 and 0.035);
   \draw[icon,fill=hInk!25] (-0.1,-0.03) rectangle (0.1,0.01);
   \foreach \a in {-20,0,20}{\draw[hUp!60,line width=0.3pt] (0.1,-0.01)--++(\a:0.12);}
   \foreach \a in {160,180,200}{\draw[hUp!60,line width=0.3pt] (-0.1,-0.01)--++(\a:0.12);}},
 loop/.pic={\fill[hInk!15] (-0.2,-0.12) rectangle (0.2,0.12);
   \draw[icon,densely dashed] (-0.2,0)--(0.2,0);
   \draw[icon,rounded corners=0.5pt] (-0.12,-0.1) rectangle (0.12,-0.02);
   \draw[icon,rounded corners=0.5pt] (-0.12,0.02) rectangle (0.12,0.1);},
 rsu/.pic={\draw[icon] (0,-0.2)--(0,0.0);
   \draw[icon,fill=white,rounded corners=0.8pt] (-0.09,0.0) rectangle (0.09,0.12);
   \fill[hInk] (-0.045,0.06) circle (0.012); \fill[hInk] (0.0,0.06) circle (0.012);
   \draw[icon] (0.05,0.12)--(0.05,0.2); \fill[hInk] (0.05,0.2) circle (0.014);
   \draw[hUp!70,line width=0.35pt] (0.05,0.2) ++(-30:0.07) arc (-30:30:0.07);
   \draw[hUp!70,line width=0.35pt] (0.05,0.2) ++(-35:0.12) arc (-35:35:0.12);
   \draw[hUp!70,line width=0.35pt] (0.05,0.2) ++(150:0.07) arc (150:210:0.07);
   \draw[hUp!70,line width=0.35pt] (0.05,0.2) ++(145:0.12) arc (145:215:0.12);},
 signal/.pic={\draw[icon] (0,-0.2)--(0,-0.1); \draw[icon,fill=hInk!80,rounded corners=1pt] (-0.06,-0.1) rectangle (0.06,0.2);
   \fill[red!70] (0,0.14) circle (0.028); \fill[yellow!80!orange] (0,0.05) circle (0.028); \fill[green!60!black] (0,-0.04) circle (0.028);},
 car/.pic={\draw[icon,fill=white,rounded corners=1.5pt] (-0.22,-0.08)--(-0.22,0.02)--(-0.1,0.03)--(-0.05,0.12)--(0.1,0.12)--(0.16,0.03)--(0.22,0.02)--(0.22,-0.08)--cycle;
   \fill[hInk] (-0.12,-0.09) circle (0.04); \fill[hInk] (0.12,-0.09) circle (0.04);
   \draw[icon,fill=hInk!30] (0.0,0.13) rectangle (0.06,0.17);},
 robot/.pic={\draw[icon,fill=white,rounded corners=1pt] (-0.15,-0.08) rectangle (0.15,0.1);
   \foreach \x in {-0.1,0,0.1}{\fill[hInk] (\x,-0.1) circle (0.03);}
   \draw[icon] (0.11,0.1)--(0.11,0.21); \fill[hDn] (0.11,0.21)--(0.18,0.19)--(0.11,0.17)--cycle;},
 humanoid/.pic={\draw[icon,fill=white] (-0.04,0.1) rectangle (0.04,0.18); \draw[icon,fill=white] (-0.055,-0.04) rectangle (0.055,0.09);
   \draw[icon] (-0.03,-0.04)--(-0.04,-0.17) (0.03,-0.04)--(0.04,-0.17) (-0.055,0.07)--(-0.1,-0.02) (0.055,0.07)--(0.1,-0.02);
   \fill[hUp] (-0.018,0.145) circle (0.01); \fill[hUp] (0.018,0.145) circle (0.01);},
 drone/.pic={\draw[icon] (-0.17,-0.1)--(0.17,0.1) (-0.17,0.1)--(0.17,-0.1);
   \foreach \x/\y in {-0.17/-0.1,0.17/0.1,-0.17/0.1,0.17/-0.1}{\draw[icon,fill=white] (\x,\y) ellipse (0.09 and 0.03);}
   \draw[icon,fill=hInk!70] (-0.05,-0.035) rectangle (0.05,0.035); \draw[icon,fill=white] (0,-0.07) circle (0.022);},
}
\newcommand{\agent}[6][]{%
  \node[wm=hL0, minimum width=#6, minimum height=1.0cm, #1] (#2) at (#3,\yZ) {};
  \pic[scale=0.95] at ($(#2)+(0,0.22)$) {#4};
  \node[nm] at ($(#2)+(0,-0.27)$) {#5};}
\newcommand{\agentB}[6]{%
  \node[wm=hL0, minimum width=#6, minimum height=1.0cm] (#1) at (#2,\yZ) {};
  \pic[scale=0.95] at ($(#1)+(0,0.26)$) {#3};
  \node[nm, align=center] at ($(#1)+(0,-0.24)$) {#4\\[-2pt]#5};}
\newcommand{\edge}[3][]{%
  \path (#2.north) ++(-0.06,0) coordinate (eu) (#2.north) ++(0.06,0) coordinate (ed);
  \draw[up,#1] (eu) -- (eu |- #3.south);
  \draw[dn,#1] (ed |- #3.south) -- (ed);}
\def\yZ{0.6}\def\yA{2.1}\def\yB{3.5}\def\yC{4.9}
\foreach \y/\n/\c in {\yC/L3\,$\cdot$\,City/10+\,km\,$\cdot$\,min--days,
                      \yB/L2\,$\cdot$\,District/1--5\,km\,$\cdot$\,minutes,
                      \yA/L1\,$\cdot$\,Site/0.1--1\,km\,$\cdot$\,$\sim$1\,s,
                      \yZ/L0\,$\cdot$\,Agent/m\,$\cdot$\,10--100\,ms}{
  \node[lvl] at (-0.15,\y+0.12) {\n};
  \node[clk] at (-0.15,\y-0.2) {\c};}
\agent[dashed, draw=hL0!40!black, opacity=0.6, text opacity=1]{z0}{0.95}{car}{AV (next)}{1.4cm}
\agent{z1}{3.4}{car}{AV}{0.9cm}
\agent{z2}{4.6}{car}{AV}{0.9cm}
\agent{z3}{6.0}{robot}{delivery}{1.3cm}
\agent{z4}{7.575}{humanoid}{humanoid}{1.35cm}
\agentB{dz}{9.1}{drone}{private}{drone}{1.2cm}
\agentB{dt}{11.05}{drone}{infrastructure}{drone}{2.0cm}
\node[wm=hL1, minimum width=2.0cm, minimum height=0.85cm] (a1) at (1.2,\yA) {};
\pic at ($(a1)+(-0.5,0.12)$) {camera}; \pic at ($(a1)+(0,0.12)$) {lidar}; \pic at ($(a1)+(0.5,0.12)$) {signal};
\node[nm] at ($(a1)+(0,-0.27)$) {intersection};
\node[wm=hL1, minimum width=2.2cm, minimum height=0.85cm] (a2) at (4.0,\yA) {};
\pic at ($(a2)+(-0.3,0.12)$) {camera}; \pic at ($(a2)+(0.3,0.12)$) {rsu};
\node[nm] at ($(a2)+(0,-0.27)$) {road link};
\node[wm=hL1, minimum width=4.3cm, minimum height=0.85cm] (a3) at (7.55,\yA) {};
\pic at ($(a3)+(-0.3,0.12)$) {camera}; \pic at ($(a3)+(0.3,0.12)$) {loop};
\node[nm] at ($(a3)+(0,-0.27)$) {curb};
\node[wm=hL2, minimum width=4.9cm, minimum height=0.8cm] (b1) at (2.65,\yB) {};
\node[nm] at ($(b1)+(0,0.12)$) {district}; \node[sub] at ($(b1)+(0,-0.16)$) {transit, fleet summaries};
\node[wm=hL2, minimum width=6.65cm, minimum height=0.8cm] (b2) at (8.725,\yB) {};
\node[nm] at ($(b2)+(0,0.12)$) {district}; \node[sub] at ($(b2)+(0,-0.16)$) {transit, fleet summaries};
\node[wm=hL3, minimum width=7.6cm, minimum height=0.8cm] (c1) at (6.1,\yC) {};
\node[nm, font=\sffamily\scriptsize\bfseries] at ($(c1)+(0,0.12)$) {city}; \node[sub] at ($(c1)+(0,-0.16)$) {probes, weather, events, tolling};
\edge[opacity=0.35]{z0}{a1}
\foreach \c in {z1,z2}{\edge{\c}{a2}}
\foreach \c in {z3,z4,dz}{\edge{\c}{a3}}
\edge{dt}{b2}
\foreach \c/\p in {a1/b1,a2/b1,a3/b2}{\edge{\c}{\p}}
\foreach \c in {b1,b2}{\edge{\c}{c1}}
\node[font=\sffamily\scriptsize, text=hDn, anchor=east, align=right] at (10.9,2.4) {goal:\\cover\\link $e$};
\draw[lat] (z1.east) -- (z2.west);
\draw[lat] (a1.east) -- (a2.west);
\draw[lat] (a2.east) -- (a3.west);
\draw[lat] (b1.east) -- (b2.west);
\draw[hand] (z1.west) -- (z0.east);
\node[font=\sffamily\scriptsize, text=hLat, anchor=south] at (2.3,0.7) {hand-over};
\node[font=\sffamily\scriptsize\bfseries,text=hInk,anchor=north] at (4.9,-0.95) {(a) A city as a hierarchy of world models};
\begin{scope}[xshift=13.65cm]
  \node[draw=hInk!40, fill=hInk!5, rounded corners=2pt, minimum width=4.8cm, minimum height=0.5cm, nm] (par) at (2.3,4.75) {parent node $p(n)$};
  \node[draw=hInk!40, fill=hInk!5, rounded corners=2pt, minimum width=4.8cm, minimum height=0.5cm, nm] (chi) at (2.3,0.6) {children $\mathrm{Ch}(n)$};
  \node[draw=hE!70!black, fill=hE!15, rounded corners=2pt, minimum width=1.35cm, minimum height=0.85cm, align=center, font=\sffamily\scriptsize] (E) at (0.65,2.6) {\textbf{Encode}\\[1pt]$z_n^{k}$};
  \node[draw=hP!70!black, fill=hP!12, rounded corners=2pt, minimum width=1.35cm, minimum height=0.85cm, align=center, font=\sffamily\scriptsize] (F) at (2.3,2.6) {\textbf{Predict}\\[1pt]$\hat z_n^{k+1:k+H}$};
  \node[draw=hU!70!black, fill=hU!12, rounded corners=2pt, minimum width=1.35cm, minimum height=0.85cm, align=center, font=\sffamily\scriptsize] (U) at (3.95,2.6) {\textbf{Utilize}\\[1pt]$u_n,\ \{g_c\}$};
  \draw[->, hInk, line width=0.55pt] (E) -- (F);
  \draw[->, hInk, line width=0.55pt] (F) -- (U);
  \draw[->, hInk!70, line width=0.45pt] (3.55,2.175) -- (3.55,1.7) -- node[below=-1pt, font=\sffamily\scriptsize, text=hInk!80]{imagined rollouts} (2.45,1.7) -- (2.45,2.175);
  \draw[raw,->] (-0.75,2.75) node[left, font=\sffamily\scriptsize, text=hLat]{$o_n$} -- (-0.025,2.75);
  \draw[lat]    (-0.75,2.45) node[left, font=\sffamily\scriptsize, text=hLat]{$b_{n'n}$} -- (-0.025,2.45);
  \draw[->, hInk, line width=0.6pt] (U.east) -- node[above=-1pt, font=\sffamily\scriptsize]{$u_n$} node[below=-1pt, font=\sffamily\scriptsize, text=hLat]{world} (5.4,2.6);
  \draw[up] (E.north) -- node[pos=0.7, right=-1pt, font=\sffamily\scriptsize, text=hUp]{$m^{\uparrow}_n$} (0.65,4.5);
  \draw[hUp, line width=0.5pt, densely dotted] (2.0,3.025) -- node[pos=0.5, right=-1pt, font=\sffamily\scriptsize, text=hUp]{$V_n$} (2.0,3.55) -- (0.65,3.55);
  \draw[dn] (2.6,4.5) -- node[pos=0.4, right=-1pt, font=\sffamily\scriptsize, text=hDn]{$\beta_n$} (2.6,3.025);
  \draw[dn] (3.95,4.5) -- node[pos=0.4, right=-1pt, font=\sffamily\scriptsize, text=hDn]{$g_n$} (U.north);
  \draw[up] (0.65,0.85) -- node[pos=0.35, right=-1pt, font=\sffamily\scriptsize, text=hUp]{$\{m^{\uparrow}_c\}$} (E.south);
  \draw[dn] (4.3,2.175) -- node[pos=0.65, right=-1pt, font=\sffamily\scriptsize, text=hDn]{$\{\beta_c, g_c\}$} (4.3,0.85);
  \node[anchor=north, font=\sffamily\scriptsize, text=hInk] at (2.3,0.2) {%
    \begin{tabular}{@{}l@{\hspace{8pt}}l@{}}
      \tikz[baseline=-2pt]{\draw[up](0,0)--(0.4,0);}~$m^{\uparrow}=(\phi(z),\Sigma,V)$ &
      \tikz[baseline=-2pt]{\draw[lat](0,0)--(0.4,0);}~sibling latent\\[1pt]
      \tikz[baseline=-2pt]{\draw[dn](0,0)--(0.4,0);}~$m^{\downarrow}=(\beta,g)$ &
      \tikz[baseline=-2pt]{\draw[raw,->](0,0)--(0.4,0);}~own sensing (local)\\[1pt]
      \tikz[baseline=-2pt]{\draw[hand](0,0)--(0.4,0);}~parent or role change &
    \end{tabular}};
  \node[font=\sffamily\scriptsize\bfseries,text=hInk,anchor=north] at (2.3,-0.95) {(b) Anatomy of any node $n$};
\end{scope}
\end{tikzpicture}%

%% file: sec/2_background.tex
\section{Background and Related Work}
\label{sec:related}


\textbf{World models and the encode, predict, utilize loop.}
The idea that an agent carries a small model of the world and uses it to explore alternatives before acting goes back to Craik~\cite{craik1943nature}. Modern world models develop this idea by learning how the environment evolves and allowing a controller to evaluate possible actions in imagined futures. Different approaches train a controller within a learned latent dynamics model~\cite{ha2018world,hafner2020dreamer,hafner2023dreamerv3}, plan with a value-equivalent model~\cite{schrittwieser2020muzero}, or predict future representations rather than pixels~\cite{assran2023ijepa,assran2025vjepa2,zhou2024dinowm}. Video generators are increasingly framed as world simulators~\cite{brooks2024sora,bruce2024genie}, and driving is the most active application~\cite{hu2023gaia1,gao2024vista,guan2025role}. Despite this diversity, these approaches share a common structure: they encode observations into a latent state $z_t = E(o_{\le t})$, predict how that state evolves under candidate actions, $\hat{z}_{t+1:t+H} = F(z_t,a_{t:t+H-1})$, and use these predictions for downstream tasks such as planning or control. We take this encode, predict, utilize loop as the basic unit of our hierarchy, which extends the loop by specifying what information each model receives and produces at its interface with other models.


\textbf{Hierarchy in learning and planning.} Hierarchical reinforcement learning methods, including feudal reinforcement learning~\cite{dayan1993feudal,vezhnevets2017feudal} and goal-conditioned hierarchies~\cite{nachum2018hiro,sutton1999options}, allow a higher-level manager to set goals in a latent space that a lower-level worker learns to achieve. Within world models, Director~\cite{hafner2022director} uses a goal-setting manager and a goal-reaching worker within the latent space of a single learned model; THICK~\cite{gumbsch2024thick} learns a coarse model over sparse latent changes in a finer model; hierarchical latent planners decompose long-horizon tasks across levels of a JEPA-style model~\cite{zhang2026hierarchical}; hierarchical world models have been used to control humanoids from vision~\cite{hansen2024hierarchical}; and HiP composes foundation models for language-level, visual, and motor planning~\cite{ajay2023hip}. These works establish two principles we build on: goals can be represented in latent space, and managers can be trained based on the outcomes of their workers. However, these approaches do not address the broader organizational problem we consider: coordinating heterogeneous nodes with different sensors, owners, and decision timescales, while propagating feasibility information upward and remaining functional when a node becomes unavailable.

\textbf{Multi-agent communication and cooperative perception.}
Agents can learn what to say to each other by backpropagating through the channel~\cite{sukhbaatar2016commnet,foerster2016learning}. Cooperative perception made this practical on the road: V2VNet~\cite{wang2020v2vnet}, When2com~\cite{liu2020when2com}, V2X-ViT~\cite{xu2022v2xvit}, and Where2comm~\cite{hu2022where2comm} share intermediate features, train end-to-end through communication, and show that sharing a compact latent can beat sharing raw sensors at a fraction of the bandwidth. Multi-agent model-based RL learns shared latent dynamics across agents~\cite{egorov2022mamba}, while communicative world models enable vehicles to exchange predicted latents~\cite{wang2025egocentric}. These results provide a foundation for the lowest level of our hierarchy, demonstrating the potential of learned latent communication. However, these approaches primarily focus on flat coordination among peers, rather than hierarchical coordination across different decision timescales and goal levels.


\textbf{Multi-scale traffic management.} Traffic management has long relied on hierarchical coordination. SCATS and SCOOT combine local controllers with regional coordination~\cite{sims1980scat,hunt1981scoot}; classical traffic control organizes strategies across spatial scales~\cite{papageorgiou2003review,papageorgiou2002ramp}; macroscopic fundamental diagrams support perimeter control at the district level~\cite{geroliminis2008mfd,aboudolas2013perimeter}; and multi-agent RL for traffic signals spans decentralized policies~\cite{chen2020mplight,chu2020multiagent}, network-level cooperation~\cite{wei2019colight}, and feudal manager-worker schemes~\cite{ma2020feudal}. Urban foundation models and digital twins further aim to represent cities at scale~\cite{zhang2024urbangeneral,batty2018digital}. Despite these advances, existing approaches typically rely on hand-specified traffic dynamics (e.g., LWR, CTM, and MFD~\cite{lighthill1955kinematic,daganzo1994cell}) or learn policies within simulators rather than predictive models of system dynamics. Moreover, coordination often relies on scalar aggregates rather than learned latent representations, without explicitly checking the feasibility of requested actions through imagined rollouts. The same holds in for low-altitude air mobility: WMs exist for the navigation of a single drone~\cite{zheng2026worldfly}, but we know of none conditioned on airspace management decisions such as slots, altitude layers, or geofences. Diffusion models have also been used to synthesize crosstrack deviation trajectories of small drones for simulation~\cite{gupta2026crosstrack}, and could serve as a drone's local predictor of deviation, but they are not conditioned on airspace management decisions. \Cref{tab:positioning} summarizes this gap.


\begin{table}[t]
\centering
\caption{\textbf{Positioning} (\yes\ present, \partialmark\ partial, \no\ absent). HWM combines learned dynamics at every node with multi-level, multi-clock organization, latent messages both ways, and feasibility feedback.}
\vspace{-7pt}
\label{tab:positioning}
\small
\setlength{\tabcolsep}{3pt}
\begin{tabular}{@{}L{2.8cm}*{6}{>{\centering\arraybackslash}p{0.66cm}}@{}}
\toprule
Line of work & \multicolumn{1}{c}{\rotatebox{90}{learned dyn.}} & \multicolumn{1}{c}{\rotatebox{90}{multi-level}} & \multicolumn{1}{c}{\rotatebox{90}{multi-clock}} & \multicolumn{1}{c}{\rotatebox{90}{latents up}} & \multicolumn{1}{c}{\rotatebox{90}{goals down}} & \multicolumn{1}{c@{}}{\rotatebox{90}{feas. up}} \\
\midrule
Single-scene WMs~\cite{hafner2023dreamerv3,hu2023gaia1,gao2024vista} & \yes & \no & \no & \no & \no & \no \\
City-scale generative sim.~\cite{tan2025scenediffuser} & \yes & \no & \no & \no & \no & \no \\
Hierarchical RL / planning in WMs~\cite{vezhnevets2017feudal,hafner2022director,zhang2026hierarchical} & \yes & \yes & \partialmark & \partialmark & \yes & \no \\
Cooperative perception~\cite{wang2020v2vnet,hu2022where2comm} & \partialmark & \no & \no & \yes & \no & \no \\
Hierarchical traffic control~\cite{sims1980scat,ma2020feudal} & \no & \yes & \yes & \no & \partialmark & \no \\
\textbf{HWM (this paper)} & \yes & \yes & \yes & \yes & \yes & \yes \\
\bottomrule
\end{tabular}
\vspace{-3pt}
\end{table}

%% file: sec/3_why_a_city_not_one_wm.tex
\section{Why a City Is Not One World Model}
\label{sec:why}

\textbf{Sensing modalities.}
A city's sensors differ in many ways. Most importantly in terms of modality: Loop detectors use electromagnetic induction to sense metallic body of vehicles for counting tasks, cameras capture real visible light passively to form images, etc. More recently, other modalities are also finding their ways into traffic sensing infrastructure, including LiDARs, RADARs, thermal imaging sensors, etc. Moreover, wide availability of internet in urban areas and advent of V2X communication has enabled more heterogeneous sensing modalities to be part of city-scale intelligence.

\textbf{Three sensor families.}
Sensors differ not only in modality but in how they relate to space and time. Fixed sensors offer temporal depth: a roadside camera, lidar, loop, or signal controller watches the same hundred metres for years~\cite{meng2026infrastructure}. Embodied sensors offer spatial breadth: a vehicle's suite, a phone's GPS, or a robot's cameras move through the city and see what no fixed sensor covers~\cite{caesar2020nuscenes}. Aerial sensors such as drones sit in between. They can be equipped with cameras and also include extra sensors such as internal state sensors including battery levels and also atmospheric sensors such a wind, pressure, and height sensors.

\begin{table*}[!t]
\centering
\caption{\textbf{Anatomy of the hierarchy.} Each level is a world model with its own scope, clock, inputs, latent state, and actions. Inputs are either direct (the node's own sensors, plus latents from adjacent siblings) or indirect (messages from its children); raw streams never leave the node that senses them. Direct actions $u_n$ are interventions a node applies itself; delegated goals $g_c$ are objectives it assigns to its children.}
\vspace{-5pt}
\label{tab:anatomy}
\footnotesize
\setlength{\tabcolsep}{3pt}
\renewcommand{\arraystretch}{0.98}
\begin{tabular}{@{}L{1.2cm}L{1.7cm}L{6.5cm}L{3.4cm}L{3.8cm}@{}}
\toprule
Level & Scope, clock & Inputs: direct / indirect & Latent state captures & Actions: direct $u_n$ / delegated $g_c$ \\
\midrule
L0 Agent & metres; 10 to 100\,ms & cameras, lidar, radar, GPS (in case of AVs, humanoids, delivery robots); atmospheric sensors (wind, pressure, etc), battery level etc. (in case of drones); latents from nearby agents / none & objects, occupancy, free space, own intent & steer, brake, walk path, hover or relocate / none \\
\addlinespace[2pt]
L1 Site & 0.1 to 1\,km; about 1\,s & fixed roadside cameras, lidar, radar, loops, signal phase and timing, curb sensors (fixed region of interest); latents from adjacent sites / agents messages & queues, conflicts, turning flows, curb and sidewalk use, stop dwell & signal phase, speed advice, slot and curb allocation / subgoals for AVs, robots, drones \\
\addlinespace[2pt]
L2 District & 1 to 5\,km; minutes & transit vehicle locations, fleet summaries / sites messages, reports from tasked drones & accumulation and MFD state, origin-destination flows, transit and freight loads & perimeter gating, bus and freight dispatch / site targets, drone coverage and transport tasks \\
\addlinespace[3pt]
L3 City & 10+\,km; 15\,min to days & aggregated probes, weather, events, tolling data / districts messages & demand, network state, emissions, equity indicators & pricing, traveller information, policy what-ifs / district targets \\
\bottomrule
\end{tabular}
\vspace{-12pt}
\end{table*}

\textbf{Why one model fails?}
Despite many sensing modalities and their spatio-temporal heterogeneity, deep neural networks and by extension WMs have shown remarkable results for single-object-multi-sensor scenarios. However, a city is far bigger system and feeding all of these streams into one model fails for five compounding reasons.
\begin{itemize}
    \item \textbf{Volume:} Sensors across a city generate huge amounts of data. One 128-beam LiDAR can emit millions of points per second. Taken at the city scale, raw ingestion becomes a networking problem before it can be used for learning and prediction. Intermediate feature sharing has proven to be far cheaper and even more accurate. For example, Where2comm~\cite{hu2022where2comm} used over $10^{5}\times$ less communication while outperforming dense-sharing baselines.

    \item \textbf{Timescale:} A single model has to run at the fastest clock over the largest state. This results in compounding of rollout errors and exponentially growing search; even for signal control alone, centralized learning becomes infeasible as the joint action space explodes~\cite{chu2020multiagent}.

    \item \textbf{Fragility:} A monolith is a single point of failure and a single attack surface. ~\cite{sims1980scat} showed that having a distributed intelligence across local, regional, and central computers, is more feasible for deployment and provides a local fallback when links fail.

    \item \textbf{Governance:} Raw videos of pedestrians being shared from local to central centers risks privacy concerns. Agencies, fleets, and telecom operators can share summaries far more readily as it enables privacy-preserving learning~\cite{mcmahan2017communication}.

    \item \textbf{Re-Training Costs:} A monolithic WM must be retrained whenever a new sensor type appears.
\end{itemize}

The above challenges are not unique to an specific deep learning model but are general for an monolith. However, the standardization of encode-predict-utilize framework for WMs enable a hierarchical setup, where each node (a model) can be built from the same loop at every level, that can imagine the consequence of a goal before accepting it.

%% file: sec/4_HWM_for_a_city.tex
\section{Hierarchical World Models for the City}
\label{sec:hwm}

Before formalizing the encode-predict-utilize framework, here we define the variables that make it easier to understand how we envision a unified HWM architecture.

\subsection{The organization}
\label{sec:org}
In this setup, a city is a time-varying tree with levels $\ell=0,\dots,L$ (\cref{fig:hierarchy}a, \cref{tab:anatomy}). While $L$ (total levels) can vary, for the sake of simplicity, we set $L=3$. At lowest level, $\ell=0$, are the mobile agents such as autonomous cars, humanoids, last-mile delivery robots, drones, etc. They sense usually via cameras, LiDARs, radars etc., including special case of drones where added atmospheric (wind, pressure, etc.) and internal state (battery level, quality of its radio link, etc.) sensors gets increased importance. The region-of-interest keeps changing for these agents so their actions also include parameters that directly affect their state, for example moving from one place to another. This level includes special case of drones, that can become stationary or moving based on their role; for example, delivery drones are often moving whereas drones acting as aerial sensor might stay in one location. {Site} models sit at $\ell=1$ and although have same/similar sensor modalities as mobile agents, their sensors are fixed at one location and capture same region of interest over time. Their actions are more indirect like changing traffic signal state. They are responsible for sites, such as an intersection, a link, a curb, or a transit stop. District models ($\ell=2$) cover a few square kilometres and fuse transit vehicle locations and fleet summaries. The top-most WM sit at city level ($\ell=3$) and aggregates probes, weather, events, and tolling. At each level, there can be multiple parallel nodes $n=0,\dots,N$. A node $n$ has only one parent $p(n)$, arbitrary number of children $\Ch(n)$, and a clock $\Delta_{\ell(n)}$ that slows by roughly an order of magnitude per level.


\textbf{Sensing and Actuation can be direct or indirect.}
Our framework allows sensing and actuation to be direct or indirect; for example, a node can have directly sense via a real-world sensors, e.g. a camera, or it can take sense at its level by averaging latents sent by its children. However, raw streams are never passed to other nodes in the same or different levels. 
By construction, this constraint (\cref{sec:why}) requires the information to be compressed and makes the cognitive load of each node feasible.

\textbf{Membership is dynamic.}
Nodes, especially at the lower levels (in this case at $\ell=0$ may change their parent, for example a drone is a node whose parent changes as it moves. It can be an agent doing its own task or can act as child acting as infrastructure node being tasked by a district node that delegates it the goal, for example, ``cover link $e$ for ten minutes''. The drone node then reports what it sees. A fleet vehicle moves from site to site. A node that goes offline is simply absent from $\Ch(n)$ at the next step, so a parent's encoder must tolerate a variable set of children.


\textbf{Siblings may exchange latents directly as inputs to each other.} Adjacent world models may interact at a faster timescale than their common parent. For example, two intersections connected by a road link may exchange boundary latents $b_{nn'}$, where $b_{nn'}$ represents information passed from node $n$ to its sibling $n'$, such as vehicle departures from intersection A toward B. Similar to cooperative perception between vehicles~\cite{wang2020v2vnet,hu2022where2comm}, these shared latents are incorporated directly into the receiving model's inputs rather than treated as hierarchical messages.

\subsection{The node}
\label{sec:node}
Every node is a complete world model with the same anatomy (\cref{fig:hierarchy}b). It encodes its own observations and its children's messages into a latent state; lower-levels nodes (moving agents, intersections, etc.) often encode raw modalities and as the levels go higher summaries are increasingly aggregated. Each node predict rollouts of that latent under candidate actions, using predictive context from its parent to see beyond its own sensors. It utilizes the rollouts to choose two kinds of action: direct interventions $u_n$ that it applies itself (a phase, a speed advisory, a dispatch, a toll) and delegated goals $g_c$ for its children. A leaf has no children and no delegated goals, the root has no parent and no incoming context. The framework unifies nodes at all levels and changes happen only in scope, clock, and the content of the latents.

\subsection{Messages}
\label{sec:messages}
Nodes at different levels communicate via two message types (\cref{tab:messages}). The upward message $m_n\up$ answers three questions for the parent: what is here (a summary $\phi_n(z_n)$), how sure (an uncertainty $\Sigma_n$), and what can I do (a feasibility estimate $V_n(\cdot)$ over the goals the parent might assign). The downward message $m_n\dn=(\beta_n,g_n)$ carries two things: Predictive context $\beta_n$ is information about the world beyond the child's sensors that improves its prediction, for example, a platoon is approaching, a lane upstream is blocked, etc. It describes something that may or may not happen, and it enters the child's predictor. A goal $g_n$ is a requested objective, for example, clear the arriving demand, keep side-street waiting under 90\,s. It describes what the parent wants, and it enters the child's objective. Keeping them separate lets a child distinguish a fact it should prepare for from an instruction and can negotiate on goals that it can't feasibly complete.

\begin{table}[t]
\centering
\caption{\textbf{Message vocabulary}. A scaled-down example considering two intersections is demonstrated in \cref{sec:example}.}
\vspace{-5pt}
\label{tab:messages}
\small
\setlength{\tabcolsep}{2pt}
\renewcommand{\arraystretch}{1.0}
\begin{tabular}{@{}L{1.0cm}L{0.9cm}L{3.4cm}L{2.8cm}@{}}
\toprule
Symbol & Dir. & Content & Example (\cref{sec:example}) \\
\midrule
$\phi_n(z_n)$ & up & compact summary of the node's latent state & queue at A, arrivals, platoon ETA \\
\addlinespace[2pt]
$\Sigma_n$ & up & uncertainty of the summary & ETA 90\,s $\pm$ 15\,s \\
\addlinespace[2pt]
$V_n(g)$ & up & predicted cost or achievable fraction of goal $g$, from imagined rollouts
& on intersection, side-street storage overflows at 70\% of the request \\
\addlinespace[2pt]
$\beta_n$ & down & predictive context: what will arrive from beyond the node's sensors & about 40 vehicles arrive at intersection B in 90\,s \\
\addlinespace[2pt]
$g_n$ & down & goal, budget, or constraint the parent requests & serve the arterial, side wait $\le$ 90\,s, no spillback \\
\bottomrule
\end{tabular}
\vspace{-2pt}
\end{table}

%% file: sec/5_formal_account.tex
\section{Formalization and Coordination}
\label{sec:math}

\subsection{A generic node formulation}
\label{sec:nodeeq}
Let $n$ index nodes, $\ell(n)$ its level, and $k$ the step of node $n$ on its own clock, so that one step of $n$ lasts $\Delta_{\ell(n)}$ seconds. Let $o_n^k$ be the observations of sensors attached directly to $n$, $\{m_c\up\}_{c\in\Ch(n)}$ the latest messages of its children, and $(\beta_n^k,g_n^k)$ the latest context and goal from its parent. Node $n$ runs encode-predict-utilize operations as follow:
\begin{align}
  z_n^{k} &= E_n\big(z_n^{k-1},\, o_n^{k},\, \{m_c\up\}_{c\in\Ch(n)}\big), \label{eq:encode}\\
  \hat z_n^{k+1:k+H_n} &= F_n\big(z_n^{k},\, a_n^{k:k+H_n-1},\, \beta_n^{k}\big), \label{eq:predict}\\
  a_n^{k\star} &= \argmin_{u_n,\{g_c\}}\; J_n\big(\hat z_n;\, g_n^{k}\big) + \lambda \textstyle\sum_{c} V_c(g_c), \label{eq:utilize}
\end{align}
\textbf{Encode} equation (\ref{eq:encode}) updates the state from the previous belief, the node's own sensors, and its children's summaries; a leaf has no third argument. Then \textbf{predict} equation (\ref{eq:predict}) rolls the state forward over the node's horizon $H_n$ under a candidate action sequence, conditioned on the parent's context $\beta_n$, which is how a downstream signal can predict an arriving platoon it cannot yet see. Finally, utilize equation (\ref{eq:utilize}) chooses direct actions and delegated goals jointly, scoring the imagined rollout $\hat z_n=\hat z_n^{k+1:k+H_n}$ against the goal it was given through $J_n(\hat z_n;g)=\sum_{h=1}^{H_n} c_n(\hat z_n^{k+h};g)$ and pricing each delegated goal $g_c$, $c\in\Ch(n)$, by the child's reported feasibility. The action $a_n=(u_n,\{g_c\})$ is thus an intervention in the world and a set of goals for the children at once, the double role of a manager who both acts and delegates.


\subsection{Feasibility and one-window coordination}
\label{sec:feasibility}
A child's feasibility value $V_c(g)$ is the cost its own world model predicts for achieving goal $g$ under its local constraints:
\begin{equation}
  V_c(g) \;=\; \min_{a_c}\; J_c\big(\hat z_c(a_c),\, g\big) \quad \text{s.t.\ local constraints}, \label{eq:feas}
\end{equation}
estimated either by imagined rollouts of $F_c$ for a few candidate goals or by a learned critic that amortizes them, and reported as a cost, as an achievable fraction of the request, or both (\cref{tab:messages}). Because a parent prices goals with feasibility reported at the previous window, it should not assign a goal to a child that it cannot do. However, if it does, the child's next $V_c$ is large and the parent re-plans at its next step. \Cref{alg:window} states one parent window of this procedure. It demonstrates an iterative within-window negotiation, in which a parent proposes, a child evaluates, and the exchange repeats until a goal is accepted. Negotiative communication raises questions regarding  convergence, latency, and trainability (\cref{sec:agenda}) that are out of the scope of this paper, we therefore discuss it only as an extension in this manuscript and leave the in-depth analysis to a later writing.

\begin{algorithm}[t]
\caption{One parent window of hierarchical encode, predict, utilize (node $n$ with children $\Ch(n)$, clock ratio $r$)}
\label{alg:window}
\begin{algorithmic}[1]
\For{each child $c\in\Ch(n)$, in parallel, for $r$ child steps}
  \State $z_c \gets E_c(z_c, o_c, \{m_{c'}\up\}_{c'\in\Ch(c)})$ \Comment{encode, \cref{eq:encode}}
  \State $\hat z_c \gets F_c(z_c, a_c, \beta_c)$ \Comment{predict with held $\beta_c$}
  \State $a_c \gets$ \cref{eq:utilize} with held $g_c$; apply $u_c$
  \State estimate $V_c(\cdot)$ by rollouts for candidate goals \Comment{\cref{eq:feas}}
\EndFor
\State $m_c\up \gets (\phi_c(z_c), \Sigma_c, V_c(\cdot))$, aggregated over the window
\State $z_n \gets E_n(z_n, o_n, \{m_c\up\})$ \Comment{parent encodes}
\State $\hat z_n \gets F_n(z_n, a_n, \beta_n)$ \Comment{parent predicts}
\State $(u_n,\{g_c\}) \gets$ \cref{eq:utilize}, pricing $g_c$ by $V_c(g_c)$
\State send $(\beta_c, g_c)$ to each child; apply $u_n$; send $m_n\up$ to $p(n)$
\State \textbf{if} $V_c(g_c) > \tau$ at any child step \textbf{then} the child sends $m_c\up$ early and $n$ re-plans (event trigger)
\end{algorithmic}
\end{algorithm}
\setlength{\textfloatsep}{10pt plus 1pt minus 25pt}

\subsection{Cross-level temporal coordination}
\label{sec:clocks}
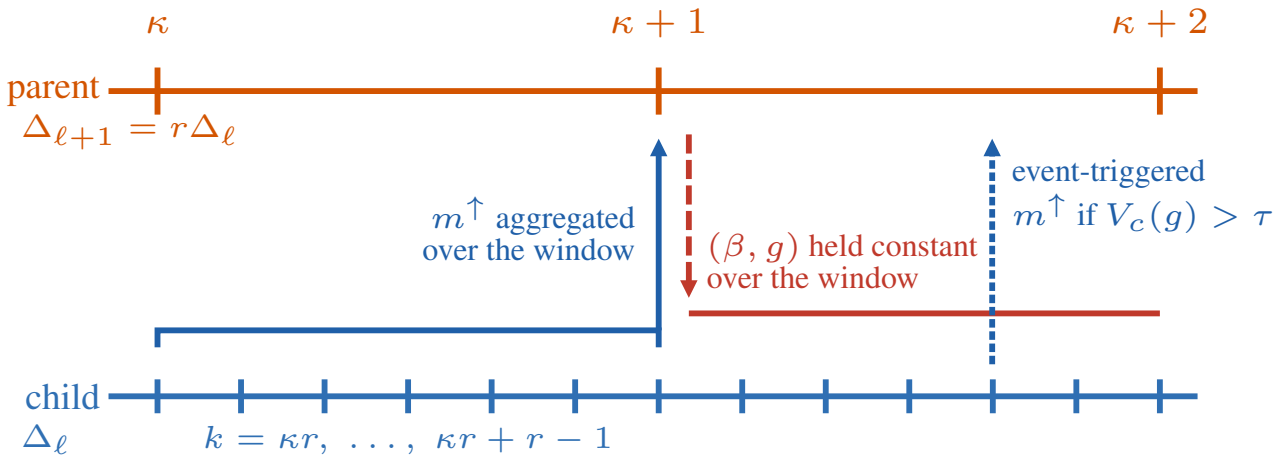
\begin{figure}[H]
\centering
\input{fig/coupling_of_clock}
\vspace{-15pt}
\caption{\textbf{Coupling of clocks.} A parent steps once per $r$ child steps. Upward messages are aggregated over the window; downward context and goals are held until the next parent step; a child whose feasibility estimate exceeds a threshold may send early.}
\label{fig:clocks}
\vspace{-15pt}
\end{figure}

To handle the concept of changing frequency of encode-predict-utilize cycles in different levels, $k$ is proposed to not have one unit of physical time. For example, $k=1,2,3$ means seconds for a signal controller and months for a pricing model. A parent at level $\ell+1$ steps once per $r_\ell=\Delta_{\ell+1}/\Delta_\ell$ child steps, so child step $k$ falls in parent window $\kappa=\lfloor k/r_\ell\rfloor$ (\cref{fig:clocks}). Upward messages are aggregated over the window (the latest summary, the maximum uncertainty, the feasibility of the last rollout); downward context and goals are held constant until the next parent step. This zero-order hold lets \cref{eq:encode,eq:predict,eq:utilize} be written per node without a global clock. Two refinements seem necessary in practice and are left open: an event trigger that lets a child send early when $V_c(g_c)$ exceeds a threshold $\tau$ (last line of \cref{alg:window}), and a staleness term that discounts a held $\beta$ as it ages, as latency-aware cooperative perception does for delayed features~\cite{lei2022latency}.



\subsection{Training strategies}
\label{sec:training}
Training a hierarchy of neural models with bidirectional message passing poses challenges for end-to-end optimization. Therefore, we envision three plausible training regimes.
(i) Stagewise. Each node is trained on its own data as an ordinary world model, with the message encoder $\phi_n$ fitted to a fixed interface specification, similar to how feudal schemes train managers and workers using separate objectives~\cite{dayan1993feudal,ma2020feudal}. This is the only regime compatible with nodes owned by different agencies. (ii) Window-wise end-to-end. Within one parent window the computation graph parent $\to(\beta,g)\to$ child $\to m\up\to$ parent is acyclic. Therefore, a loss at the parent can be backpropagated through the messages received from its children, as in cooperative perception methods trained through their communication channels~\cite{wang2020v2vnet,hu2022where2comm}. Feasibility critics can be trained by regression on the costs of imagined rollouts.
(iii) Self-supervised latent prediction. Each node learns a JEPA-style predictor of its own future latent representation~\cite{assran2025vjepa2} with $\beta$ as an extra conditioning input, so that the value of context is learned as a reduction in prediction error, and goal-conditioned heads are added afterwards. These three regimes are not mutually exclusive. For example, regime (iii) can pretrain nodes that are subsequently coupled through regime (ii), while regime (i) allows individual agencies to keep their models private.

\vspace{-10pt}

\begin{figure*}[t]
\centering
\resizebox{0.94\textwidth}{!}{\input{fig/fig_worked_example_v15}}
\caption{\textbf{Worked example.} (a) Two intersection WMs, A upstream and B downstream, are the only children of one district WM; A's loop detector sees a platoon that B's camera cannot see yet, and B has a short side street. (b) One window of the district WM, read left to right. A and B encode their own observations and send their summaries, uncertainties, and feasibilities upward in the same window (1, 2); the district WM fuses both messages, predicts that A's discharge reaches B in about 90\,s, and sends each child a context and a goal at the same time (3, 4); A and B test their goals by imagined rollouts under their contexts (5) and then act, or report a high feasibility cost with the fraction they can deliver (6), in which case the next window re-plans both goals.}
\label{fig:corridor}
\vspace{-10pt}
\end{figure*}
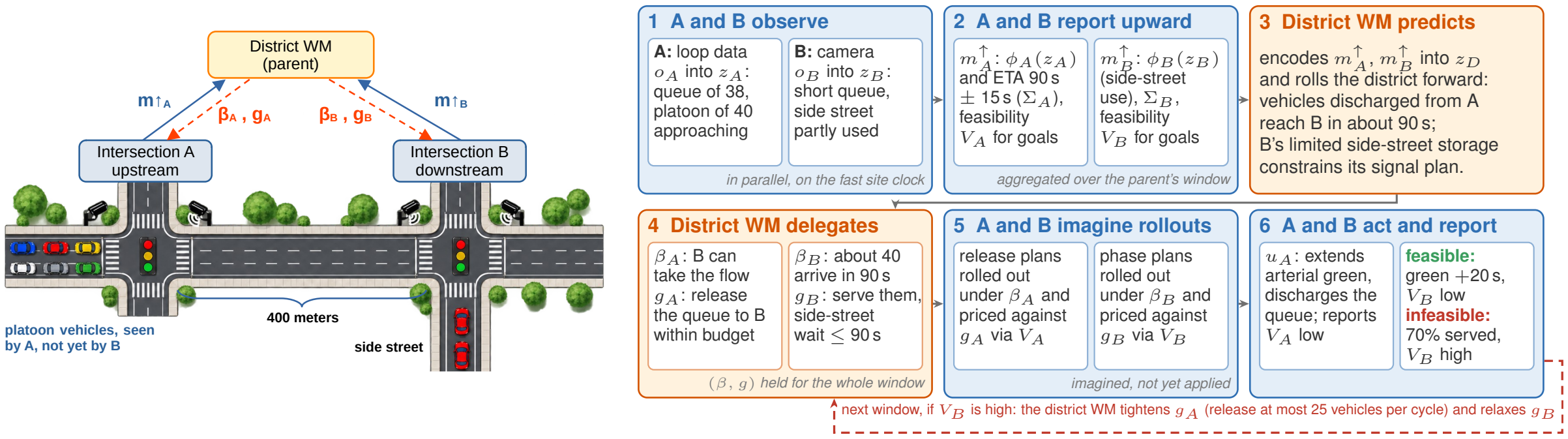

%% file: fig/coupling_of_clock.tex
\definecolor{cParent}{HTML}{D35400}
\definecolor{cChild}{HTML}{2F6FB3}
\definecolor{cMsg}{HTML}{1F5FA8}
\definecolor{cGoal}{HTML}{C0392B}

  \begin{tikzpicture}[x=0.001493\columnwidth, y=0.001493\columnwidth,
      line width=1.1pt,
      >={Triangle[length=3.4pt,width=3pt]},
      lab/.style={font=\fontsize{7}{7}\selectfont, inner sep=0pt},
      ann/.style={font=\fontsize{6}{6}\selectfont, inner sep=0pt}]
    \def\yparent{249}  
    \def\ychild{87}    
    \def\xk{85}        
    \def\xkone{351}    
    \def\xktwo{617}    
    \def\nsub{6}       

    \draw[cParent] (59,\yparent) -- (637,\yparent);
    \foreach \x/\t in {\xk/{\kappa}, \xkone/{\kappa+1}, \xktwo/{\kappa+2}} {
      \draw[cParent] (\x,\yparent-12.5) -- (\x,\yparent+12.5);
      \node[lab, cParent, anchor=base] at (\x,280) {$\t$};
    }
    \node[lab, cParent, anchor=east] at (56,\yparent) {parent};
    \node[ann, cParent, anchor=west] at (11,227) {$\Delta_{\ell+1}=r\Delta_{\ell}$};

    \draw[cChild] (59,\ychild) -- (637,\ychild);
    \foreach \i in {0,...,12} {
      \draw[cChild] ({\xk+\i*(\xkone-\xk)/\nsub},\ychild-9)
                 -- ({\xk+\i*(\xkone-\xk)/\nsub},\ychild+9);
    }
    \node[lab, cChild, anchor=east] at (56,\ychild) {child};
    \node[ann, cChild, anchor=west] at (11,64) {$\Delta_{\ell}$};
    \node[ann, cChild] at (218,64) {$k=\kappa r,\;\dots,\;\kappa r+r-1$};

    \draw[cMsg] (\xk,113) -- (\xk,122) -- (\xkone,122) -- (\xkone,113);
    \draw[cMsg, ->] (\xkone,122) -- (\xkone,224);
    \node[ann, cMsg, anchor=east, align=right] at (340,176)
      {$m^{\uparrow}$ aggregated\\over the window};

    \draw[cGoal, ->, dash pattern=on 3.6pt off 1.2pt] (367,226) -- (367,139);
    \draw[cGoal] (367,131) -- (\xktwo,131);
    \node[ann, cGoal, anchor=west, align=left] at (375,159)
      {$(\beta,g)$ held constant\\over the window};

    \draw[cMsg, ->, dash pattern=on 1.6pt off 0.7pt] (528,104) -- (528,224);
    \node[ann, cMsg, anchor=west, align=left] at (537,193)
      {event-triggered\\$m^{\uparrow}$ if $V_c(g)>\tau$};
  \end{tikzpicture}

%% file: fig/fig_worked_example_v15.tex
\providecolor{hUp}{HTML}{2166AC}
\providecolor{hDn}{HTML}{C0392B}
\providecolor{hL1}{HTML}{E4EEF8}\providecolor{hL1e}{HTML}{2F6FB3}
\providecolor{hL2}{HTML}{FFF2DE}\providecolor{hL2e}{HTML}{D35400}
\providecolor{hOk}{HTML}{EAF5EC}\providecolor{hOke}{HTML}{3A9D5D}
\providecolor{hBad}{HTML}{FBE9E7}\providecolor{hBade}{HTML}{C0392B}
\providecolor{hInk}{HTML}{333333}
\begin{tikzpicture}[
  font=\sffamily\scriptsize, >={Stealth[length=3.4pt,width=2.8pt]},
  up/.style={->, hUp, line width=0.75pt},
  dn/.style={->, hDn, line width=0.75pt, densely dashed},
  flow/.style={->, hInk!70, line width=0.7pt},
  card/.style 2 args={draw=#2, fill=#1, rounded corners=3pt, line width=0.6pt,
      minimum width=3.6cm, minimum height=2.3cm, inner sep=0pt},
  sub/.style 2 args={draw=#2, fill=#1, rounded corners=2pt, line width=0.5pt,
      minimum width=1.64cm, minimum height=1.56cm, inner sep=0pt},
  ctitle/.style={font=\sffamily\scriptsize\bfseries, anchor=north west, inner sep=0pt},
  cbody/.style={font=\sffamily\fontsize{6.4}{7.6}\selectfont, anchor=north west, inner sep=0pt, align=left, text=hInk},
  pbody/.style={font=\sffamily\fontsize{6}{6.9}\selectfont, anchor=north west, inner sep=0pt, align=left, text=hInk},
  cnote/.style={font=\sffamily\tiny\itshape, anchor=south east, inner sep=0pt, text=hInk!65},
  ptitle/.style={font=\sffamily\scriptsize\bfseries, text=hInk, anchor=north},
]
\node[inner sep=0pt, anchor=center] (setting) at (2.2,3.7)
  {\includegraphics[width=7.4cm]{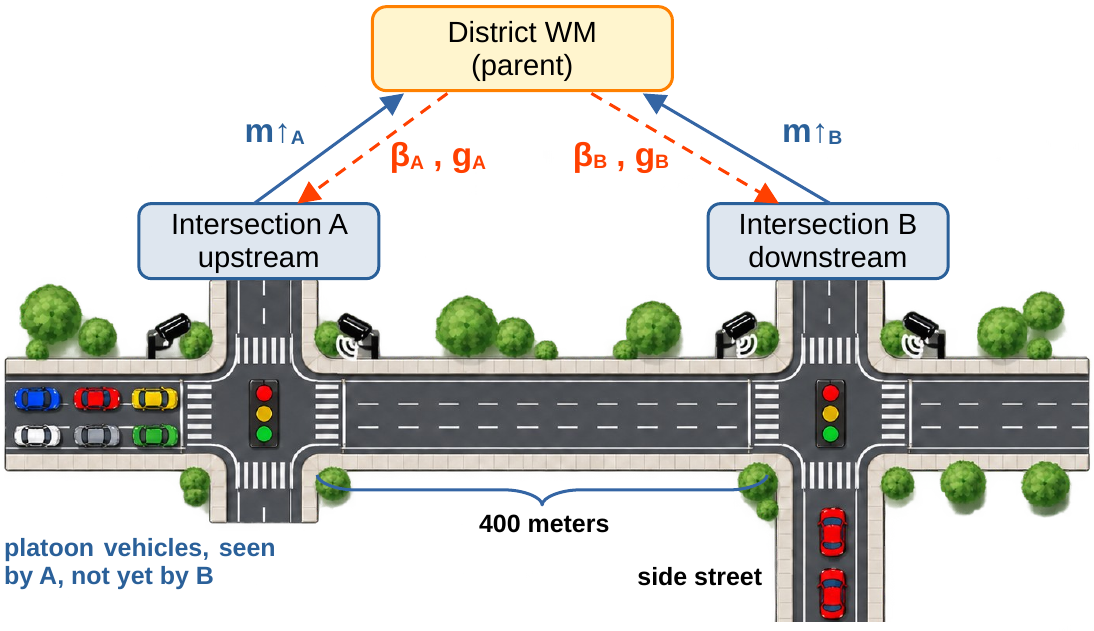}};
\node[ptitle] at (2.2,0.62) {(a) Setting: one district WM, two intersection WMs};
\newcommand{\stepcard}[7]{
  \node[card={#4}{#5}] (#1) at (#2,#3) {};
  \node[ctitle, text=#5] at ($(#1.north west)+(0.12,-0.1)$) {#6};
  \node[cbody] at ($(#1.north west)+(0.12,-0.48)$) {#7};}
\newcommand{\pairedcard}[8]{
  \node[card={#4}{#5}] (#1) at (#2,#3) {};
  \node[ctitle, text=#5] at ($(#1.north west)+(0.12,-0.1)$) {#6};
  \node[sub={white}{#5!55}, anchor=north west] (#1A) at ($(#1.north west)+(0.12,-0.4)$) {};
  \node[pbody] at ($(#1A.north west)+(0.07,-0.08)$) {#7};
  \node[sub={white}{#5!55}, anchor=north east] (#1B) at ($(#1.north east)+(-0.12,-0.4)$) {};
  \node[pbody] at ($(#1B.north west)+(0.07,-0.08)$) {#8};}
\pairedcard{s1}{8.1}{4.95}{hL1}{hL1e}{1\ \ A and B observe}%
  {\textbf{A:} loop data\\$o_A$ into $z_A$:\\queue of 38,\\platoon of 40\\approaching}%
  {\textbf{B:} camera\\$o_B$ into $z_B$:\\short queue,\\side street\\partly used}
\node[cnote] at ($(s1.south east)+(-0.1,0.08)$) {in parallel, on the fast site clock};
\pairedcard{s2}{11.85}{4.95}{hL1}{hL1e}{2\ \ A and B report upward}%
  {$m_A^{\uparrow}$: $\phi_A(z_A)$\\and ETA 90\,s\\$\pm$ 15\,s ($\Sigma_A$),\\feasibility\\$V_A$ for goals}%
  {$m_B^{\uparrow}$: $\phi_B(z_B)$\\(side-street\\use), $\Sigma_B$,\\feasibility\\$V_B$ for goals}
\node[cnote] at ($(s2.south east)+(-0.1,0.08)$) {aggregated over the parent's window};

\stepcard{s3}{15.6}{4.95}{hL2}{hL2e}{3\ \ District WM predicts}{encodes $m_A^{\uparrow}$, $m_B^{\uparrow}$ into $z_D$\\and rolls the district forward:\\vehicles discharged from A\\reach B in about 90\,s;\\B's limited side-street storage\\constrains its signal plan.}

\pairedcard{s4}{8.1}{2.45}{hL2}{hL2e}{4\ \ District WM delegates}%
  {$\beta_A$: B can\\take the flow\\$g_A$: release\\the queue to B\\within budget}%
  {$\beta_B$: about 40\\arrive in 90\,s\\$g_B$: serve them,\\side-street\\wait $\le$ 90\,s}
\node[cnote] at ($(s4.south east)+(-0.1,0.08)$) {$(\beta,g)$ held for the whole window};
\pairedcard{s5}{11.85}{2.45}{hL1}{hL1e}{5\ \ A and B imagine rollouts}%
  {release plans\\rolled out\\under $\beta_A$ and\\priced against\\$g_A$ via $V_A$}%
  {phase plans\\rolled out\\under $\beta_B$ and\\priced against\\$g_B$ via $V_B$}
\node[cnote] at ($(s5.south east)+(-0.1,0.08)$) {imagined, not yet applied};
\pairedcard{s6}{15.6}{2.45}{hL1}{hL1e}{6\ \ A and B act and report}%
  {$u_A$: extends\\arterial green,\\discharges the\\queue; reports\\$V_A$ low}%
  {\textcolor{hOke}{\textbf{feasible:}}\\green $+$20\,s,\\$V_B$ low\\\textcolor{hBade}{\textbf{infeasible:}}\\70\% served,\\$V_B$ high}
\draw[flow] (s1.east) -- (s2.west);
\draw[flow] (s2.east) -- (s3.west);
\draw[flow] (s3.south) -- ++(0,-0.1) -| ($(s4.north)+(1.35,0)$);
\draw[flow] (s4.east) -- (s5.west);
\draw[flow] (s5.east) -- (s6.west);
\draw[dn] ($(s6.east)+(0,-0.7)$) -- ++(0.22,0) |- ($(s4.south)+(0.6,-0.42)$) -- ($(s4.south)+(0.6,0)$);
\node[font=\sffamily\tiny, text=hDn, fill=white, inner sep=1.5pt, anchor=south] at (13.18,0.98) {next window, if $V_B$ is high: the district WM tightens $g_A$ (release at most 25 vehicles per cycle) and relaxes $g_B$};
\node[ptitle] at (11.85,0.62) {(b) One parent window: summaries go up once, context and goals come down once};
\end{tikzpicture}

%% file: sec/6_worked_examplee.tex
\section{Worked Example and a Minimal Test to Evaluate the Framework}
\label{sec:example}
In this section, we demonstrate the framework via a scaled-down version of the city, taking only two intersections and their WMs at $\ell=1$ parented by a district WM at $\ell=2$. For simplicity, moving WMs (at $\ell=0)$ and central city WM ($\ell=3)$ are not considered in this example.

\textbf{The setting.}
This scenario involves two signalized intersections, upstream (intersection A) and downstream (intersection B) that sit 400\,m apart on an arterial (\cref{fig:corridor}a). Both are site models ($\ell=1$). Their parent WM is at the district level ($\ell=2$) and have no other children, operating on a slower clock than the two sites, with district-level single time step spanning several site-level steps (\cref{sec:clocks}).
A has a loop detector, B has a camera, and the district WM has no sensors of its own: all it knows arrives as $m_A^{\uparrow}$ and $m_B^{\uparrow}$. A sees a queue of 38 vehicles and a platoon of about 40 more approaching; B cannot see the platoon yet, and its side street holds only 120\,m of queued vehicles.

\textbf{One window in six steps.}
\Cref{fig:corridor}b follows one window of the district WM from the first observations at the two sites to the controls they apply.
This window shows how \cref{alg:window} works with one parent and two children WMs. A and B run on the faster site clock, so each completes several encode, predict, utilize steps within one window of the district WM; their upward messages are aggregated over the window, and the downward context and goals are held across it (\cref{sec:clocks}).

\emph{(1) A and B observe.}
At every site step $k$, each intersection WM encodes its own observation with \cref{eq:encode}: A folds the loop-detector data $o_A^k$ (counts, occupancy, phase) into $z_A^k$, and B folds the camera data $o_B^k$ (queue, side-street occupancy, phase) into $z_B^k$. Both are leaves, so the child-message term of \cref{eq:encode} is empty, and the platoon is represented in $z_A$ but not yet in $z_B$.

\emph{(2) A and B report upward.}
At the end of window $\kappa$, each site sends the district WM an upward message $m_c^{\uparrow}=(\phi_c(z_c),\Sigma_c,V_c(\cdot))$ (\cref{sec:messages}; \cref{alg:window}, line 7). For A, $\phi_A(z_A)$ carries the queue and the expected arrivals, $\Sigma_A$ states that the platoon reaches B in 90\,s $\pm$ 15\,s, and $V_A(\cdot)$ prices candidate goals such as releasing the queue at different rates. For B, $\phi_B(z_B)$ carries the queue and the side-street occupancy, $\Sigma_B$ the confidence in them, and $V_B(\cdot)$ the cost of serving different arrival volumes. Both messages travel in the same window, neither site addresses the other directly.

\emph{(3) The district WM predicts.}
The district WM has no sensors, so for it \cref{eq:encode} reduces to fusing $m_A^{\uparrow}$ and $m_B^{\uparrow}$ into $z_D^{\kappa}$. Its predictor (\cref{eq:predict}) then rolls the district forward over a horizon $H_D$ of several site steps: vehicles released by A become arrivals at B, the platoon reaches B in about 90\,s, and B's 120\,m side street is the constraint that binds first. Only the parent can make this prediction, because only the parent holds both sites in one state.

\emph{(4) The district WM delegates to both.}
The district WM solves \cref{eq:utilize}; it has no actuator, so $u_D$ is empty and its action is the pair of goals $(g_A,g_B)$, each priced by the feasibility $V_c(g_c)$ received in step (2). It then sends both children a context and a goal at the same time (\cref{alg:window}, line 11). A receives the context $\beta_A$, ``B can absorb the arterial flow during this window'', and the goal $g_A$, ``discharge the queue toward B at a bounded rate, with little change to the current plan''. B receives the context $\beta_B$, ``about 40 vehicles arrive in 90\,s'', which its camera could not provide, and the goal $g_B$, ``serve the arterial and keep side-street waiting under 90\,s''. At both sites the context enters the predictor and the goal enters the objective (\cref{sec:messages}), and both pairs are held for the rest of the window.

\emph{(5) A and B imagine rollouts.}
Each site runs \cref{eq:predict} under its context, A over candidate release patterns given $\beta_A$ and B over candidate phase plans given $\beta_B$, and prices each candidate against its goal with \cref{eq:feas}, which yields $V_A(g_A)$ and $V_B(g_B)$. A goal is thus tested in imagination before it is accepted, using only the local model, the local constraints, and the context received.

\emph{(6) A and B act, or report back.}
A finds that holding its arterial green discharges the queue within the rate allowed by $g_A$; it applies $u_A$ (\cref{alg:window}, line 4) and reports a low $V_A(g_A)$ in its next upward message. At B two outcomes are possible. If extending the arterial green by 20\,s clears the platoon within the side-street limit, B applies $u_B$ and reports a low $V_B(g_B)$. If instead the side street would overflow once 70\% of the platoon has been served, B reports a high $V_B(g_B)$ with that achievable fraction rather than acting blindly and, if the value exceeds $\tau$, sends it before the window ends (\cref{alg:window}, line 12). The district WM then re-plans at its next step with both goals in hand, tightening $g_A$ (release at most 25 vehicles per cycle) and relaxing $g_B$: a constraint discovered at B is resolved by adjusting A. One window thus exercises every quantity of \cref{sec:math}: $o$ and $z$ at each node, the upward triple $(\phi,\Sigma,V)$, the fused state $z_D$, one pair $(\beta,g)$ per child, the returned $V_c(g_c)$, and the applied controls $u$.

\textbf{Minimal test to evaluate the framework.}
Our central hypothesis is exchanging compact state and coordinating goals between specialized world models yields better system-level decisions than letting each intersection act alone. The smallest experiment that can test it is the setting in a traffic simulator (\cref{tab:poc}). Rule-based controllers under a rule-based parent would not test it, because nothing would be predicted. The node models must be learned predictors, and the experiment must show that their predictions change decisions, for example by removing $\beta_A$ or $\beta_B$ at one child and checking that its plan changes, not only its score. Conditions C0 to C2 isolate the value of summaries, context, and goals; C3 runs only if an iterative protocol has been specified. Bytes and compute matter as much as delay, since \cref{sec:why} claims coordination at a bandwidth a monolith cannot afford.

\begin{table}[!h]
\centering
\vspace{-3pt}
\caption{\textbf{Minimal test to evaluate the framework}, one parent and two children.}
\vspace{-3pt}
\label{tab:poc}
\small
\setlength{\tabcolsep}{5pt}
\begin{tabular}{@{}L{1.55cm}L{6.25cm}@{}}
\toprule
Testbed & SUMO or CityFlow~\cite{lopez2018sumo,zhang2019cityflow}; two signalized intersections 400\,m apart; repeatable demand \\
Nodes & action-conditioned latent predictors of queues and arrivals at A and B, trained from simulator logs (RSSM or JEPA style; a district predictor over $(m_A\up,m_B\up)$ \\
Conditions to test & C0: A and B run their own WM controllers, no parent. C1: children report summaries upward and the parent WM also sends each child its context $\beta$. C2: it adds goals $g$, priced by the feasibility that the children report. C3: adds iterative exchange within a window \\
Traffic Scenarios & steady demand; upstream surge or platoon; downstream blockage; a stale or missing message from one child \\
Metrics & delay, maximum queue, throughput, spillback events; bytes and compute per step; prediction error of each node with and without $\beta$ \\
What would refute it & C2 not better than C0 on delay and spillback under surges, at comparable compute, refutes the hypothesis here \\
\bottomrule
\end{tabular}
\end{table}

%% file: sec/7_Open_problems.tex
\vspace{-12pt}
\section{Open Problems and Research Scope}
\label{sec:agenda}

We identify few open research questions, outlining the clarifications needed to address each and potential starting points for future work.
\vspace{-10pt}
\paragraph{Training and negotiation.}
Regime (ii) of \cref{sec:training} provides the parent a loss and a path to reach the children, but the children keep their own objectives. Thus, the hierarchy is a bilevel problem, and a child trained to please its parent may stop serving its own safety constraints. Credit assignment becomes more difficult when parent and child clocks differ by a factor of $10$ to $10^3$. A related question is whether one exchange per parent window is sufficient. If the parent has a reliable estimate of each child's capacity through the reported $V_c$, it may be able to assign feasible goals in a single round. In practice, however, that capacity changes with traffic conditions and other local constraints. An iterative protocol may therefore be needed, but the number of exchanges must remain bounded by the clock ratio and communication latency. We leave the design and evaluation of such a protocol open.

\textbf{Interoperability and bandwidth.}
Children at different parts of the hierarchy may produce different latent representations. A parent therefore needs either a shared message space defined by a common interface or a learned adapter for each child~\cite{xu2022v2xvit}. The interface should also support versioning, so that updating one child does not require retraining or redesigning its parent. The communication and computation costs are also open questions. The content and size of $m\up$, as well as the additional computation required for feasibility rollouts, need to be measured empirically. One possible direction is confidence-gated communication, where a child sends only information that meaningfully changes the parent's prediction~\cite{hu2022where2comm}.


\textbf{Robustness and evaluation.}
In a city-scale deployment, a node may become unavailable, while a message may arrive late, become stale, or be corrupted. The intended behavior of the hierarchy is to degrade toward local autonomy rather than fail as a whole. For example, similar to the distributed operation used in SCATS~\cite{sims1980scat}, a child that temporarily loses its parent can continue running \cref{eq:encode,eq:predict,eq:utilize} using its most recent goal, while a parent can exclude an unavailable child from $\Ch(n)$. Whether this leads to graceful degradation in practice still needs to be evaluated.

%% file: sec/8_conclusion.tex
\section{Conclusion}
\label{sec:conclusion}


City-scale intelligence requires more than extending world models to larger environments, it requires coordinating specialized models that operate with different observations, decisions, and temporal horizons. In this paper, we present a vision for hierarchical world models that organize urban systems from individual agents and local sites to districts and the city level. Through a shared encode–predict–utilize framework, models exchange compact representations of their states, uncertainty, and goal feasibility, while higher levels provide predictive context and coordinated objectives. A two-intersection district WM example illustrates how this structure can support decisions that account for conditions beyond each model's local observations and operational constraints. We further establish a formal coordination mechanism and a test to evaluate the framework to examine the benefits, costs, and limitations of hierarchical coordination. Although empirical validation remains future work, this framework provides a foundation for investigating how distributed predictive models can collectively support coherent, scalable, and adaptive decision-making across urban systems.